\PassOptionsToPackage{unicode}{hyperref}
\PassOptionsToPackage{hyphens}{url}
\documentclass[
  10pt,
  letterpaper,
]{article}
\usepackage{xcolor}
\usepackage{amsmath,amssymb}
\usepackage{iftex}
\ifPDFTeX
  \usepackage[T1]{fontenc}
  \usepackage[utf8]{inputenc}
  \usepackage{textcomp} 
\else 
  \usepackage{unicode-math} 
  \defaultfontfeatures{Scale=MatchLowercase}
  \defaultfontfeatures[\rmfamily]{Ligatures=TeX,Scale=1}
\fi
\usepackage{lmodern}
\ifPDFTeX\else
\fi
\IfFileExists{upquote.sty}{\usepackage{upquote}}{}
\IfFileExists{microtype.sty}{
  \usepackage[]{microtype}
  \UseMicrotypeSet[protrusion]{basicmath} 
}{}
\makeatletter
\@ifundefined{KOMAClassName}{
  \IfFileExists{parskip.sty}{%
    \usepackage{parskip}
  }{
    \setlength{\parindent}{0pt}
    \setlength{\parskip}{6pt plus 2pt minus 1pt}}
}{
  \KOMAoptions{parskip=half}}
\makeatother
\usepackage{longtable,booktabs,array}
\usepackage{caption}
\usepackage{calc} 
\usepackage{etoolbox}
\makeatletter
\patchcmd\longtable{\par}{\if@noskipsec\mbox{}\fi\par}{}{}
\makeatother
\NewDocumentCommand\citeproctext{}{}
\NewDocumentCommand\citeproc{mm}{%
  \begingroup\def\citeproctext{#2}\cite{#1}\endgroup}
\makeatletter
 \let\@cite@ofmt\@firstofone
 \def\@biblabel#1{}
 \def\@cite#1#2{{#1\if@tempswa , #2\fi}}
\makeatother
\newlength{\cslhangindent}
\newlength{\csllabelwidth}
\newenvironment{CSLReferences}[2] 
 {\begin{list}{}{%
  \setlength{\itemindent}{0pt}
  \setlength{\leftmargin}{0pt}
  \setlength{\parsep}{0pt}
  \ifodd #1
   \setlength{\leftmargin}{\cslhangindent}
   \setlength{\itemindent}{-1\cslhangindent}
  \fi
  \setlength{\itemsep}{#2\baselineskip}}}
 {\end{list}}
\usepackage{calc}

\providecommand{\tightlist}{%
  \setlength{\itemsep}{0pt}\setlength{\parskip}{0pt}}
\usepackage{arxiv}
\ifPDFTeX
  \usepackage{newtxtext,newtxmath}
  \usepackage[scaled=0.92]{helvet}
\fi
\providecommand{\symbf}{\mathbf}  
\renewcommand{\shorttitle}{Cross-Marker Correlation Improves Masked Autoencoding}
\renewcommand{\headeright}{}
\usepackage{microtype,etoolbox,caption,float,graphicx}
\makeatletter
\patchcmd{\@maketitle}{\textsc{\undertitle}\\}{}{}{\errmessage{Preprint title label patch failed}}
\makeatother
\AtBeginEnvironment{longtable}{\small}
\usepackage{bookmark}
\IfFileExists{xurl.sty}{\usepackage{xurl}}{} 
\makeatletter
\@ifundefined{xmpquote}{}{}
\makeatother
\hypersetup{
  pdftitle={Cross-Marker Correlation Improves Masked Autoencoding of Multiplexed Images},
  hidelinks,
  pdfcreator={LaTeX via pandoc}}

\title{Cross-Marker Correlation Improves Masked Autoencoding of
Multiplexed Images}
\author{\parbox{0.95\textwidth}{\centering Adriano Martinelli¹*, Marianna Kruithof-de Julio², Marianna Rapsomaniki³\\[6pt]{\normalfont\footnotesize ¹ University Hospital Basel, Basel, Switzerland.\\[3pt]² University of Bern and Inselspital, Bern, Switzerland.\\[3pt]³ Biomedical Data Science Center, Lausanne University Hospital,
Switzerland.\\[3pt]*Corresponding author: adriano.martinelli@unibas.ch.}}}
\date{}

\begin{document}
\maketitle
\begin{abstract}
Masked autoencoders (MAEs) are increasingly applied to multiplexed
tissue images, although their standard reconstruction objective was
developed for natural images and does not explicitly account for the
distinct statistical and biological properties of multiplexed tissue
images. To address this gap, we augment MAE pretraining with an
auxiliary loss for predicting whole-tile cross-marker correlations from
partially masked imaging mass cytometry images and examine
signal-conditional reconstruction loss weighting. We evaluate frozen
representations in lung (Cords) and breast (Danenberg) cancer cohorts
using tile-level cell-type abundance regression and patient-level
clinical classification. Using common downstream readouts, we compare
our models against vanilla MAEs, channel statistics, untrained encoders
and VirTues, a foundation model for spatial proteomics. To distinguish
objective effects from model capacity, we vary encoder and decoder
capacity independently, evaluating four configurations. Correlation
supervision improves five-fold mean scores at every matched capacity
across all six endpoints. Furthermore, the smallest
correlation-supervised MAE exceeds every evaluated vanilla configuration
in mean score across all six endpoints, and VirTues on five of six.
Simple image statistics remain competitive, with channel correlations
achieving higher mean scores than the default vanilla MAE and VirTues on
several endpoints. Signal-conditional weighting improves vanilla MAE
abundance prediction on Cords but provides no additional benefit
alongside correlation supervision. Increasing encoder capacity improves
abundance prediction, whereas decoder scaling yields smaller gains on
average. These results show that adapting the training objective
provides larger and more consistent gains than increasing model
capacity, while highlighting the importance of statistical and untrained
controls.
\end{abstract}

\section{Introduction}\label{introduction}

The abundance and spatial organization of different cell types within
the tumour microenvironment (TME) are associated with cancer
progression, treatment response and clinical outcome
(\citeproc{ref-keren2018}{{Keren et al.} 2018};
\citeproc{ref-cords2024}{{Cords et al.} 2024};
\citeproc{ref-danenberg2022}{{Danenberg et al.} 2022};
\citeproc{ref-meyer2025}{Meyer et al. 2025}). Such studies are enabled
by advanced multiplexed imaging technologies such as imaging mass
cytometry (IMC), which measures dozens of protein markers at subcellular
resolution in intact tissue sections (\citeproc{ref-giesen2014}{{Giesen
et al.} 2014}; \citeproc{ref-desouza2024}{{de Souza et al.} 2024}),
revealing marker expression in the context of cellular morphology and
tissue architecture. Analysing these high-dimensional images requires
computational methods that capture how molecular signals are distributed
and organized within tissue, yielding representations that support
biological characterization and clinical prediction.

Conventional IMC analysis typically begins by segmenting images into
single cells and assigning phenotypes from the marker intensities within
each cell. Although segmentation models have improved substantially in
recent years (\citeproc{ref-greenwald2022}{{Greenwald et al.} 2022}),
delineating whole cells remains challenging, with performance depending
on tissue morphology. Assigning phenotypes to the segmented cells then
requires substantial manual interpretation and curation, including
choices about marker thresholds and cell-type definitions. Uncertainty
in cell boundaries and differences in these annotation decisions
propagate into downstream analyses. Moreover, summarizing cells by their
mean marker intensities does not directly retain cellular morphology or
surrounding tissue context (\citeproc{ref-canvas}{{Tan et al.} 2025};
\citeproc{ref-kronos}{{Shaban et al.} 2025}).

Learning representations directly from images offers an appealing
complementary approach that reduces reliance on segmentation and
phenotyping decisions during feature extraction. Self-supervised
learning enables this without manual labels for pretraining and has
proved effective in digital pathology, where foundation models learn
transferable tissue representations across downstream tasks
(\citeproc{ref-bareja2026}{{Bareja et al.} 2026}). One approach to
learning image representations is masked autoencoding, in which models
reconstruct masked image regions using the visible patches as context.
Masked autoencoders (MAEs) have been used to learn general-purpose
representations from natural images (\citeproc{ref-he2022mae}{He et al.
2022}) and are increasingly being applied to biomedical modalities,
including multichannel cellular microscopy
(\citeproc{ref-kraus2024}{{Kraus et al.} 2024}) and IMC
(\citeproc{ref-canvas}{{Tan et al.} 2025};
\citeproc{ref-virtues}{{Wenckstern et al.} 2026};
\citeproc{ref-uchal2026}{{Uchal et al.} 2026}).

However, the pixel-reconstruction objective used in masked autoencoding
was developed for natural images. Unlike RGB channels, IMC channels
represent distinct molecular markers whose signals vary widely in
prevalence and dynamic range. A structural marker such as collagen may
span much of a tissue, whereas an immune marker such as CD20 may occur
only in a small but biologically meaningful subset of patches
\hyperref[figure-1]{(Figure 1A,B).} Under uniform pixel reconstruction,
numerous patches with low marker intensity can dilute the reconstruction
gradient allocated to sparse marker-positive regions. Moreover, markers
are biologically informative in combination: their joint expression
helps distinguish cell types and states. A pixelwise reconstruction loss
scores each channel separately and captures these cross-marker
relationships only implicitly.

In this work, we adapt a standard ViT-based MAE with an auxiliary
objective that supervises whole-tile cross-marker correlations alongside
pixel reconstruction. We also introduce a signal-conditional weighting
scheme based on each marker's observed patch intensities. Both
adaptations leave the masking procedure and backbone unchanged, allowing
their effects to be evaluated separately from architectural changes.
Channel correlations serve both as the auxiliary target and as a direct
image-statistic baseline, testing whether the learned representation
provides information beyond the statistic used to supervise it. Our
contributions are threefold:

\begin{enumerate}
\def\labelenumi{\arabic{enumi}.}
\tightlist
\item
  \textbf{Objective adaptations for multiplexed images.} We propose an
  auxiliary cross-marker correlation loss and evaluate
  signal-conditional patch weighting, separately and in combination.
  Correlation supervision improves mean tile-level abundance prediction
  and patient-level clinical classification across both tested lung and
  breast cancer cohorts. Patch weighting improves reconstruction-only
  abundance prediction in the lung cohort, but not when combined with
  the correlation objective in the evaluated setting.
\item
  \textbf{Controlled evaluation of objective design and model capacity.}
  We vary encoder and decoder capacity independently to distinguish the
  contribution of the training objective from that of model size.
  Training the smallest model with correlation supervision yields higher
  mean scores than every evaluated vanilla MAE configuration across six
  downstream endpoints.
\item
  \textbf{Evaluation against statistical and untrained controls.} We
  benchmark the learned representations against simple image statistics,
  architecture-matched untrained encoders and a pretrained foundation
  model under common downstream evaluation procedures. Shuffling the
  cross-marker correlation targets across tiles nearly eliminates the
  gain, supporting the importance of tile-specific correlation
  information.
\end{enumerate}

\section{Related work}\label{related-work}

\textbf{Representation learning for multiplexed tissue images.} Recent
work uses self-supervised learning to capture tissue organization
directly from unlabelled multiplexed images, complementing approaches
based on cell segmentation and phenotyping. For example, CANVAS
demonstrated that masked autoencoding enables segmentation-free analysis
of IMC, capturing tissue heterogeneity and distinguishing patient groups
with different clinical outcomes (\citeproc{ref-canvas}{{Tan et al.}
2025}). VirTues and ImmuVis also use masked reconstruction for IMC
pretraining, with architectures that accommodate varying marker panels
across cohorts (\citeproc{ref-virtues}{{Wenckstern et al.} 2026};
\citeproc{ref-uchal2026}{{Uchal et al.} 2026}). KRONOS instead uses
DINOv2 (\citeproc{ref-oquab2024}{{Oquab et al.} 2024}) self-distillation
and was pretrained on fluorescence-based spatial proteomics rather than
IMC (\citeproc{ref-kronos}{{Shaban et al.} 2025}). These developments
build on channel-aware representation learning in microscopy,
exemplified by ChannelViT and CA-MAE (\citeproc{ref-bao2024}{Bao et al.
2024}; \citeproc{ref-kraus2024}{{Kraus et al.} 2024}).

\textbf{Adapting masked reconstruction.} Prior work has adapted the
pretraining task through masking and reconstruction losses. ChA-MAEViT
masks entire channels to encourage inference across markers
(\citeproc{ref-pham2025}{Pham et al. 2025}), while VirTues masks spatial
patches independently within each marker channel
(\citeproc{ref-virtues}{{Wenckstern et al.} 2026}). {Kraus et al.}
(\citeproc{ref-kraus2024}{2024}) supplement pixel reconstruction with a
Fourier-domain loss that compares the frequency magnitudes of original
and reconstructed masked patches. This objective encourages
reconstruction of the fine textures of cellular morphology, which
standard pixel reconstruction captured poorly, and stabilizes training
of large MAEs on Cell Painting images (\citeproc{ref-bray2016}{Bray et
al. 2016}). ImmuVis predicts both marker intensities and pixelwise
variances, replacing plain squared-error reconstruction with a modified
Gaussian likelihood objective (\citeproc{ref-uchal2026}{{Uchal et al.}
2026}).

\textbf{Baselines for representation evaluation.} Simple
channel-intensity summaries and untrained neural networks retain
substantial information about biological differences between images and
can be competitive with learned representations on some bioimaging tasks
(\citeproc{ref-svatko2026}{Svatko et al. 2026}). The relative value of
pretraining therefore depends on the data and downstream task,
motivating explicit statistical and untrained controls rather than
assuming that a learned encoder is necessarily superior.

\section{Methods}\label{methods}

\subsection{Masked autoencoder
backbone}\label{masked-autoencoder-backbone}

We train and evaluate MAEs with transformer encoders and decoders of
different sizes, comparing reconstruction-only training with the
proposed objective adaptations. The default encoder is a ViT
(\citeproc{ref-dosovitskiy2021}{{Dosovitskiy et al.} 2021}) based on
\texttt{vit\_tiny\_patch16}, with the patch embedding's input channels
set to each cohort's marker panel size (40 for Cords and 38 for
Danenberg). During training, 75\% of patches are masked, and the tile
representation \(z\) is obtained by mean-pooling the encoder's patch
tokens. A lightweight transformer decoder reconstructs the masked
patches; together with the ViT-Tiny encoder, it defines the default
\texttt{tiny/light} configuration.

\begin{figure}[htbp]
\centering
\phantomsection\label{figure-1}
\includegraphics[width=\linewidth,height=0.55\textheight,keepaspectratio]{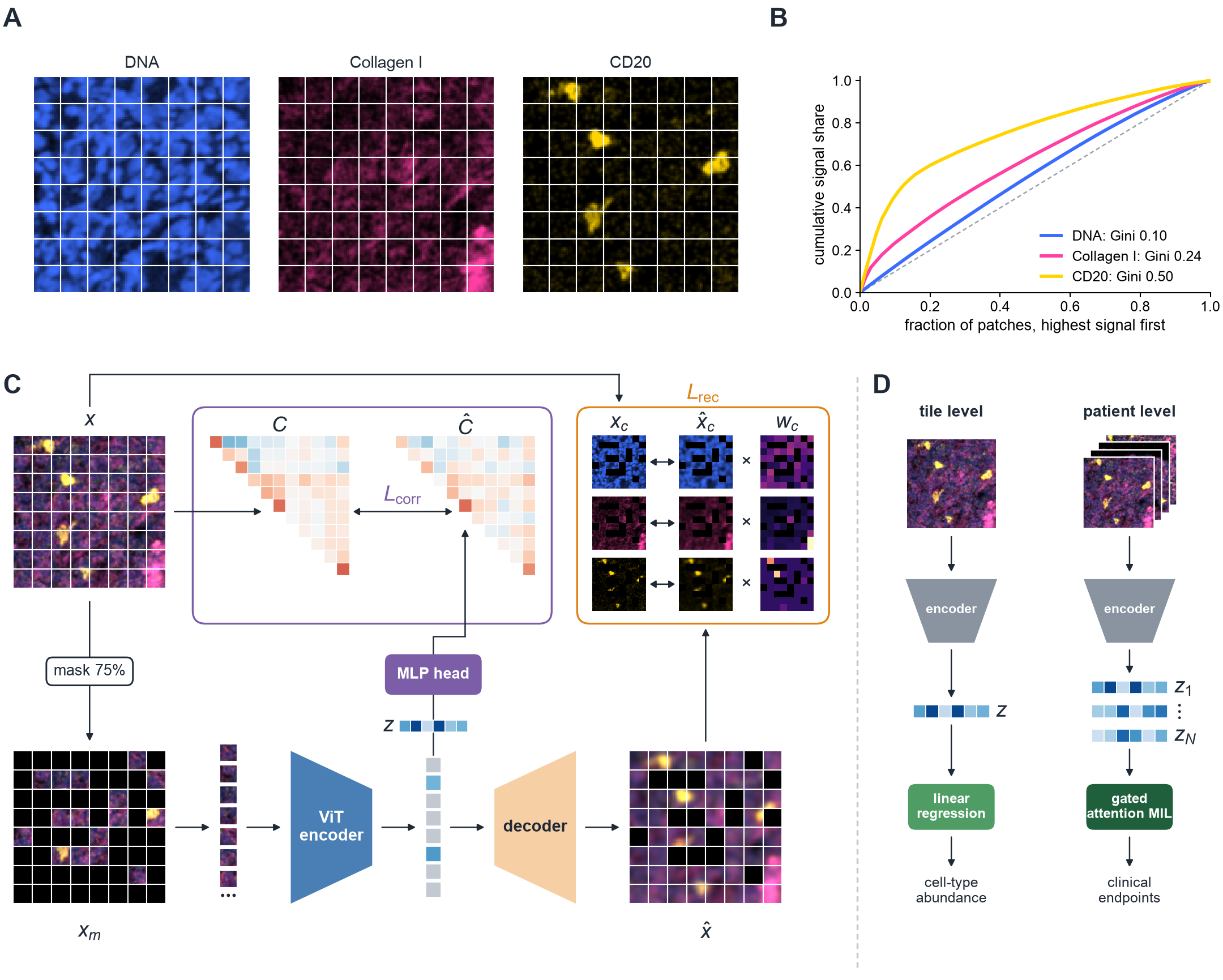}
\caption*{\textbf{\hyperref[figure-1]{Figure 1.} Marker concentration, pretraining
and evaluation.} \textbf{(A)} DNA, Collagen I and CD20 signals in one
\(128\times128\,\mathrm{px}\) Cords tile, with an \(8\times8\) grid of
\(16\,\mathrm{px}\) patches. \textbf{(B)} The curve shows the fraction
of total marker signal captured as patches are added from highest to
lowest mean intensity. The dashed line denotes equal signal across
patches; Gini quantifies concentration from 0 (equal signal) to 1 (all
signal in one patch). \textbf{(C)} We mask 75\% of the patches in tile
\(x\) to obtain \(x_m\), then encode the visible patches with a vision
transformer (ViT). The decoder receives the encoded patch tokens (blue)
together with mask tokens (grey) at the masked positions and
reconstructs the masked patches as \(\hat{x}\). A two-layer multilayer
perceptron (MLP) predicts the cross-marker correlation matrix
\(\hat{C}\) from \(z\), the mean of the encoded patch tokens. \(C\) is
the target computed across pixels of the full tile. The correlation loss
\(L_{\mathrm{corr}}\) compares their off-diagonal upper triangles. For
channel \(c\), \(x_c\) and \(\hat{x}_c\) denote input and reconstructed
intensities; \(w_c\) denotes the grid of signal-conditional patch
weights. The reconstruction loss \(L_{\mathrm{rec}}\) averages squared
reconstruction errors on masked patches, optionally multiplied
(\(\times\)) by \(w_c\). Double-headed arrows indicate loss comparisons;
black patches in the reconstruction comparison are visible patches
excluded from scoring. \textbf{(D)} A frozen encoder maps each unmasked
tile to an embedding \(z\). Linear regression predicts cell-type
abundance, defined here as arcsinh-transformed per-tile cell-type
counts. Gated-attention multiple-instance learning (MIL) aggregates
embeddings \(z_1,\ldots,z_N\) from a patient's \(N\) tiles to classify
clinical endpoints: Cords histological subtype and Danenberg
histological grade, PAM50 molecular subtype and ER status.}
\end{figure}

For the capacity experiments, we independently replace the encoder with
ViT-S or the decoder with the heavier original MAE configuration
(\citeproc{ref-he2022mae}{He et al. 2022}). This gives four
encoder--decoder combinations, with other training settings held fixed
within each matched comparison. Appendix
\hyperref[architecture-configurations]{A.1} provides the exact
configurations \hyperref[table-s1]{(Table S1)} and parameter counts
\hyperref[table-s2]{(Table S2),} and \hyperref[figure-1]{Figure 1}
summarizes pretraining and downstream evaluation. In contrast to
VirTues' marker-conditioned representations, our model is not
marker-agnostic.

\subsection{Cross-marker correlation
objective}\label{cross-marker-correlation-objective}

A two-layer MLP predicts the cross-marker Pearson correlation matrix
\(\hat{C}_b\) from the pooled encoder representation \(z\) of tile \(b\)
\hyperref[figure-1]{(Figure 1C).} The target \(C_b\) is computed across
pixels of the full tile. The encoder sees only the visible 25\% of
patches, so predicting \(C_b\) requires learning whole-tile marker
relationships from a partial view.

The loss penalizes squared prediction errors, weighted for each marker
pair by the product of its two channel-activity scores, \(a_{bc}\),
where \(b\) identifies the tile and \(c\) the marker. These scores
downweight markers with low within-tile intensity variation, including
nearly constant markers and extremely sparse markers with little signal.
Training minimizes \(L=L_{\mathrm{rec}}+\alpha L_{\mathrm{corr}}\),
where \(L_{\mathrm{rec}}\) is the vanilla MAE mean squared
reconstruction loss over masked patches and \(\alpha\) controls the
contribution of correlation supervision. The auxiliary head is discarded
after pretraining. Appendix
\hyperref[cross-marker-correlation-loss]{A.2} gives the complete loss
and activity-score definitions.

\subsection{Signal-conditional patch
weighting}\label{signal-conditional-patch-weighting}

Signal-conditional weighting redistributes each marker's reconstruction
loss towards patches with higher mean intensity.
\hyperref[figure-1]{Figure 1A,B} shows that marker signal can be
widespread or concentrated in a small subset of patches. For markers
with similar intensities across patches, weighting largely preserves the
vanilla reconstruction objective. For spatially concentrated markers, it
increases the contribution of signal-rich patches to the reconstruction
loss.

A tunable exponent \(\gamma\) controls the emphasis on signal-rich
patches. We normalize weights per marker using training-set patch
statistics and cap extreme values before restoring approximately unit
mean weight. Weighting can be applied either to reconstruction-only
training or in combination with the correlation objective. Appendix
\hyperref[reconstruction-weighting]{A.3} defines the weighting rule and
its normalization constants.

\section{Experiments}\label{experiments}

\subsection{Cohorts and preprocessing}\label{cohorts-and-preprocessing}

We evaluate representations in tissue microarray cohorts of non-small
cell lung cancer (\citeproc{ref-cords2024}{{Cords et al.} 2024}) and
breast cancer (\citeproc{ref-danenberg2022}{{Danenberg et al.} 2022}),
both profiled using IMC. \hyperref[table-1]{Table 1} summarizes cohort
sizes and prepared tiles. Following VirTues, we use
\(128\times128\,\mathrm{px}\) tiles in both cohorts.

{\setlength{\LTcapwidth}{\linewidth}\captionsetup{font=normalsize}
\begin{longtable}[]{@{}llllll@{}}
\caption*{\phantomsection\label{table-1}\textbf{\hyperref[table-1]{Table 1.} Cohort statistics.} Core
and tile counts describe the prepared dataset before foreground,
cell-count and task-specific exclusions.}\tabularnewline
\toprule\noalign{}
Cohort & Cancer & Cores & Patients & Channels & Prepared tiles \\
\midrule\noalign{}
\endfirsthead
\toprule\noalign{}
Cohort & Cancer & Cores & Patients & Channels & Prepared tiles \\
\midrule\noalign{}
\endhead
\bottomrule\noalign{}
\endlastfoot
Cords & Lung & 1,937 & 1,000 & 40 & 48,189 \\
Danenberg & Breast & 794 & 718 & 38 & 13,877 \\
\end{longtable}
}

Across cohorts, we filter out control samples where present and extract
non-overlapping tiles containing at least 75\% foreground and 16
annotated cells. Splits are five-fold and patient-grouped: 20\% of
patients are held out as test, 15\% of the remaining patients are used
for validation, and the rest for training. For our models, pixel
intensities \(x\) are transformed as \(\operatorname{arcsinh}(x/5)\),
and each channel is clipped at its 99th-percentile intensity, computed
over non-zero pixels.

\subsection{Pretraining}\label{pretraining}

Training settings are held fixed within matched objective and capacity
comparisons. Models in both cohorts train for 10,000 optimiser steps
with batch size 128. Detailed optimisation and augmentation settings are
provided in Appendix \hyperref[pretraining-and-augmentation]{A.4}.

\subsection{Downstream evaluation}\label{downstream-evaluation}

We evaluate frozen model representations on two types of downstream
task: (1) tile-level regression to predict cell type abundances within
each tile and (2) patient-level classification of clinical endpoints.

\textbf{Cell type abundance (tile-level regression).} We fit an
ordinary-least-squares regression from each frozen tile embedding to its
vector of arcsinh-transformed per-tile cell-type counts. We report
held-out test \(R^2\), averaged equally across cell types irrespective
of prevalence. The default evaluations use 22 Cords phenotypes and 32
Danenberg phenotypes.

\textbf{Clinical endpoints (patient-level classification).} We use
multiple-instance learning (MIL) with gated attention
(\citeproc{ref-ilse2018}{Ilse et al. 2018}), treating tiles as instances
and all cores from one patient as a single bag. Following VirTues
(\citeproc{ref-virtues}{{Wenckstern et al.} 2026}), we evaluate binary
histological subtype classification in Cords, restricting the task to
adenocarcinoma and squamous cell carcinoma. In Danenberg, we evaluate
three-class histological grade, five-class molecular subtype (PAM50) and
binary ER status. Patients missing a given task's annotation are
excluded from that task only. We report macro-F1. Detailed label counts
and readout settings are in Appendix
\hyperref[clinical-labels-and-mil-readout]{A.5}
\hyperref[table-s3]{(Table S3).}

\subsection{Baselines and foundation-model
comparison}\label{baselines-and-foundation-model-comparison}

Channel means and pairwise channel correlations provide image-statistic
baselines. The channel-correlation baseline uses cross-marker Pearson
correlations directly as features, while our auxiliary objective trains
the MAE to predict those same correlations. For each tile, we compute
the upper-triangular, off-diagonal Pearson correlations between channels
across pixels. These feature vectors are computed directly from the
preprocessed images and require no encoder pretraining. For abundance
prediction, we fit ordinary-least-squares regression on training-tile
features to predict arcsinh-transformed cell-type counts. For clinical
classification, the feature vectors serve as instances in the same
gated-attention MIL readout used for learned embeddings, with the same
patient-grouped splits and validation-based MIL checkpoint selection.
Architecture-matched untrained encoders additionally isolate the effect
of pretraining.

We compare our MAEs with pretrained and untrained VirTues encoders
(34.0M parameters) (\citeproc{ref-virtues}{{Wenckstern et al.} 2026}).
For pretrained VirTues, we use the authors' released weights. To compare
encoders under a common downstream evaluation protocol, we mean-pool
VirTues' encoded patch-summary tokens into one representation per tile
and use the same regression and MIL readouts as for our MAEs. This
differs from VirTues' published tissue-level evaluation, which passes
patch-summary tokens directly to attention-based MIL. Preprocessing and
channel selection are detailed in Appendix
\hyperref[virtues-comparison-protocol]{A.6}.

VirTues' pretraining corpus includes both Cords and Danenberg, whereas
our MAEs are pretrained only on the corresponding patient-grouped
training fold. The extent of overlap between VirTues' pretraining images
and our held-out images is unknown.

\subsection{Model selection}\label{model-selection}

Within each pretraining run and fold, we select the checkpoint with the
highest validation abundance \(R^2\). For \(L_{\mathrm{corr}}\)-MAE, we
select the non-zero \(\alpha\) for each model capacity using mean
validation abundance \(R^2\) across folds. For all models, the selected
encoder embeddings are reused across clinical tasks. MIL checkpoints are
selected separately using each task's validation macro-F1. Selected
\(\alpha\) values are reported in Appendix
\hyperref[selected-correlation-loss-weights]{A.7}.

\section{Results}\label{results}

\subsection{Cross-marker correlation supervision improves representation
quality}\label{cross-marker-correlation-supervision-improves-representation-quality}

\begin{figure}[htbp]
\centering
\phantomsection\label{figure-2}
\includegraphics[width=\linewidth,height=0.55\textheight,keepaspectratio]{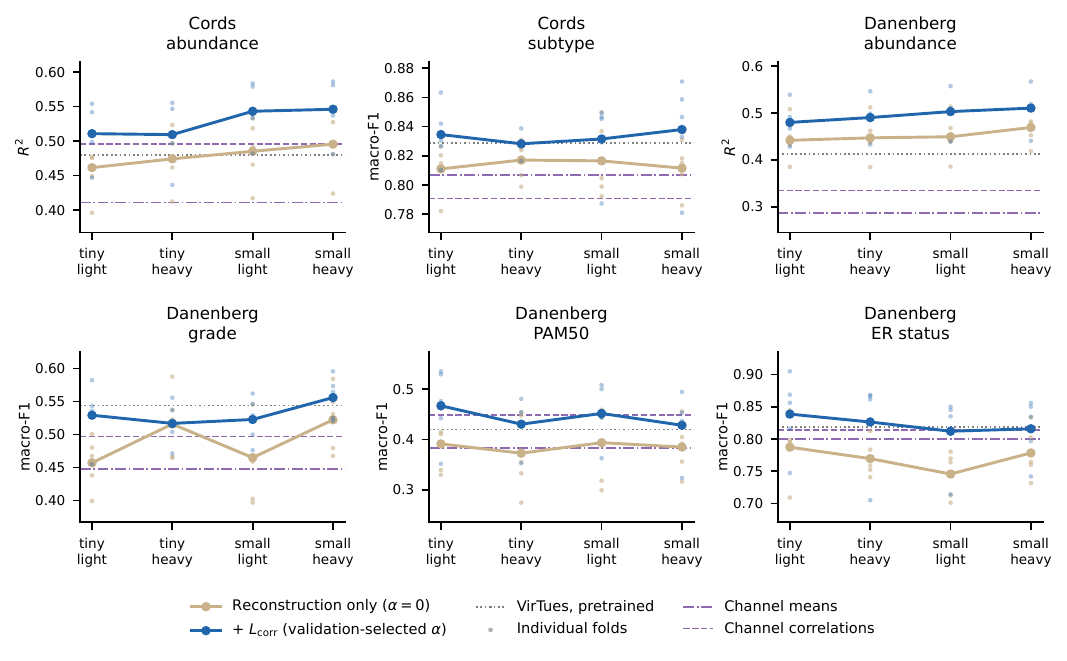}
\caption*{\textbf{\hyperref[figure-2]{Figure 2.} Test score by model capacity.}
Mean held-out test \(R^2\) (abundance) or macro-F1 (clinical endpoints)
across five patient-grouped folds. Connected points show vanilla MAE
(tan) and \(L_{\mathrm{corr}}\)-MAE with validation-selected \(\alpha\)
(blue); faint points show individual folds. Horizontal lines show mean
scores for pretrained VirTues, channel means and channel correlations.
At every endpoint, \texttt{tiny/light} with \(L_{\mathrm{corr}}\)
exceeds the mean score of every evaluated vanilla MAE capacity.}
\end{figure}

At every matched model capacity, \(L_{\mathrm{corr}}\)-MAE achieves
higher five-fold mean scores than vanilla MAE across all six primary
endpoints. The gains are 0.035--0.058 \(R^2\) and 0.011--0.026 macro-F1
in Cords, and 0.038--0.054 \(R^2\) and 0.001--0.076 macro-F1 in
Danenberg \hyperref[figure-2]{(Figure 2;} \hyperref[table-s4]{Table
S4).}

These results are robust to the choice of \(\alpha\): for the tested
\texttt{tiny/light} configuration, every non-zero \(\alpha\), across a
roughly 100-fold range, improves mean abundance \(R^2\) over vanilla
MAE, by 0.038--0.049 in Cords and 0.024--0.040 in Danenberg
\hyperref[table-s5]{(Table S5).}

\subsection{Objective design provides larger gains than capacity
scaling}\label{objective-design-provides-larger-gains-than-capacity-scaling}

Under vanilla MAE training, increasing encoder or decoder capacity
improves mean abundance \(R^2\) in both cohorts, and encoder scaling
gives larger abundance gains than decoder scaling under both objectives
\hyperref[table-s4]{(Table S4).} Clinical results are mixed, however, as
scaled vanilla models have lower mean Danenberg PAM50 and ER scores in
some configurations \hyperref[table-s4]{(Table S4),} and improve Cords
subtype classification in only three or four of five folds
\hyperref[table-s6]{(Table S6).} Adding \(L_{\mathrm{corr}}\) instead
improves mean scores on all six endpoints at every matched capacity
\hyperref[figure-2]{(Figure 2).}

\begin{figure}[htbp]
\centering
\phantomsection\label{figure-3}
\includegraphics[width=\linewidth,height=0.55\textheight,keepaspectratio]{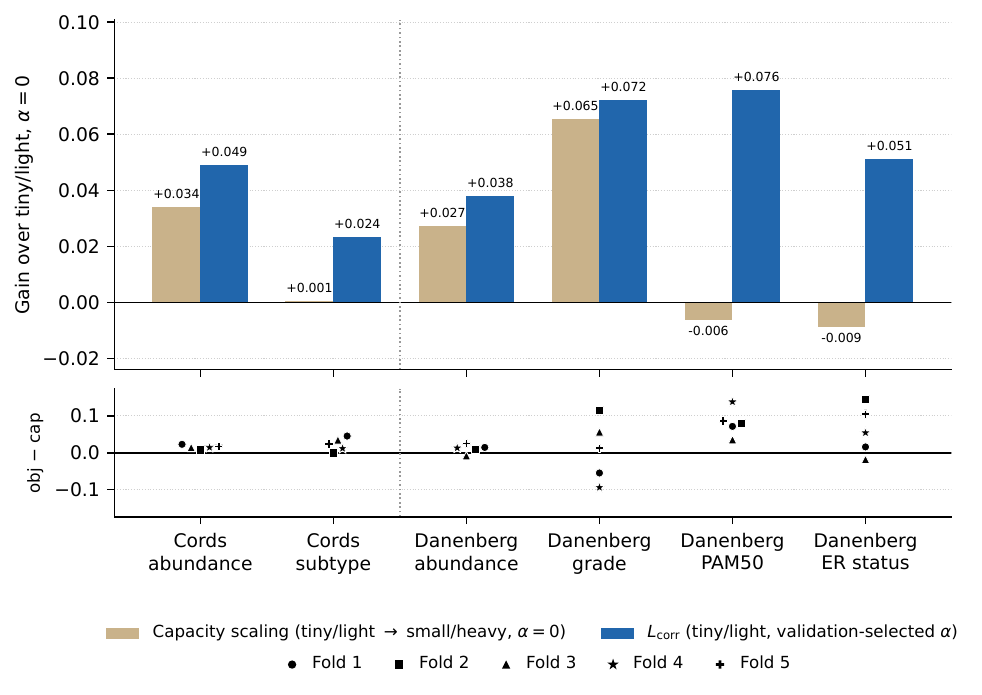}
\caption*{\textbf{\hyperref[figure-3]{Figure 3.} Objective design versus capacity
scaling.} Upper panel: mean gains from adding \(L_{\mathrm{corr}}\) at
fixed \texttt{tiny/light} capacity (blue) versus increasing both encoder
and decoder capacity to \texttt{small/heavy} under vanilla MAE training
(tan). Both gains are measured relative to the same vanilla
\texttt{tiny/light} baseline. Lower panel: within-fold difference
between the objective gain and the capacity gain (obj-cap), with symbols
identifying the five patient-grouped folds. Positive values favor the
objective change. The objective gain is larger in 25 of 30 fold-matched
endpoint comparisons; \hyperref[table-s7]{Table S7} reports the counts
by endpoint.}
\end{figure}

Notably, adding the auxiliary correlation objective to the smallest
model yields larger gains than increasing both encoder and decoder
capacity under vanilla MAE training. Starting from the same vanilla
\texttt{tiny/light} baseline, we compare adding \(L_{\mathrm{corr}}\) at
fixed capacity with scaling to vanilla \texttt{small/heavy}
\hyperref[figure-3]{(Figure 3).} The objective change yields larger mean
gains than capacity scaling on all six endpoints, by 0.011--0.015
\(R^2\) on abundance prediction and 0.007--0.082 macro-F1 on clinical
classification. The \(L_{\mathrm{corr}}\) gain exceeds the
capacity-scaling gain in 25 of 30 fold-matched endpoint comparisons
\hyperref[figure-3]{(Figure 3;} \hyperref[table-s7]{Table S7).}

\subsection{Comparison with image statistics, untrained encoders and
VirTues}\label{comparison-with-image-statistics-untrained-encoders-and-virtues}

Simple image statistics provide strong baselines. Channel correlations
achieve higher abundance \(R^2\) than the default vanilla MAE and
VirTues in Cords (0.496 versus 0.462 and 0.480), but lower \(R^2\) than
both vanilla MAE and VirTues in Danenberg (0.334 versus 0.442 and 0.413;
\hyperref[figure-2]{Figure 2;} \hyperref[table-s4]{Table S4).}

Compared with channel correlations, \(L_{\mathrm{corr}}\)-MAE achieves
higher mean scores at all evaluated capacities on both abundance tasks,
Cords subtype and Danenberg grade. The comparison is mixed for PAM50 and
ER classification, where channel correlations remain competitive.

Vanilla MAE pretraining does not consistently improve downstream
performance over architecture-matched untrained encoders. It improves
both Cords endpoints across all evaluated capacities, but on Danenberg,
vanilla \texttt{small/light} MAE scores below the untrained encoder on
grade (0.465 versus 0.509) and ER classification (0.746 versus 0.760).
Vanilla \texttt{tiny/heavy} MAE also scores slightly below its untrained
counterpart on PAM50 classification (0.373 versus 0.374;
\hyperref[table-s4]{Table S4).} By contrast, \(L_{\mathrm{corr}}\)-MAE
exceeds its architecture-matched untrained encoder on every endpoint at
every capacity, with the smallest margin on Danenberg grade
(\texttt{small/light}, 0.523 versus 0.509).

The smallest \(L_{\mathrm{corr}}\)-MAE (7.3M encoder parameters) exceeds
pretrained VirTues (34.0M encoder parameters) on both abundance tasks by
0.031--0.067 \(R^2\) and on three clinical endpoints by 0.006--0.047
macro-F1, while scoring 0.015 lower on Danenberg grade. Across the
evaluated capacities, at least one \(L_{\mathrm{corr}}\)-MAE
configuration exceeds VirTues on each endpoint, although the leading
configuration varies by endpoint \hyperref[figure-2]{(Figure 2;}
\hyperref[table-s4]{Table S4).} Vanilla \texttt{tiny/light} MAE exceeds
VirTues only on Danenberg abundance (0.442 versus 0.413). In-cohort
pretraining alone therefore does not account for the advantage of
\(L_{\mathrm{corr}}\)-MAE over VirTues.

\subsection{Shuffling correlation targets nearly eliminates the
gain}\label{shuffling-correlation-targets-nearly-eliminates-the-gain}

\begin{figure}[htbp]
\centering
\phantomsection\label{figure-4}
\includegraphics[width=0.55\linewidth,height=0.55\textheight,keepaspectratio]{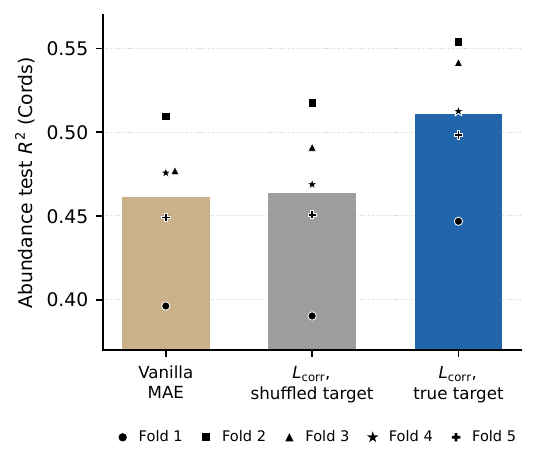}
\caption*{\textbf{\hyperref[figure-4]{Figure 4.} Shuffled-target control.} Bars
show mean Cords abundance test \(R^2\) across five patient-grouped
folds, and black symbols show the individual folds (one shape per fold,
matched across bars). Replacing each tile's correlation target with
another tile's leaves abundance prediction close to vanilla MAE. The
shuffled-target control retains about 4\% of the true-target gain and
performs below the true-target model in all five folds.}
\end{figure}

To test whether the gain depends on tile-specific correlation
information rather than the presence of an auxiliary loss alone, we
replace each tile's correlation target with another tile's target. On
Cords, this shuffled-target control (\texttt{tiny/light},
\(\alpha=1.33\)) achieves \(0.464\pm0.048\) abundance \(R^2\), below the
true-target model in all five folds and retaining only about 4\% of its
improvement over vanilla MAE \hyperref[figure-4]{(Figure 4).} This
supports tile-specific correlation structure as an informative training
signal.

\subsection{Signal-conditional weighting improves vanilla
MAE}\label{signal-conditional-weighting-improves-vanilla-mae}

We evaluate signal-conditional weighting on Cords using the
\texttt{tiny/light} configuration. Without correlation supervision,
every tested exponent \(\gamma\) improves mean abundance \(R^2\) over
uniform weighting, from 0.462 to a maximum of 0.486 at \(\gamma=2.0\)
\hyperref[table-s8]{(Table S8).} This remains below the 0.511 achieved
by \(L_{\mathrm{corr}}\)-MAE without patch weighting. To assess whether
the two adaptations combine, we add \(L_{\mathrm{corr}}\) to the
validation-selected weighting configuration (\(\gamma=2.4\)). Weighting
alone improves vanilla MAE abundance \(R^2\) from 0.462 to 0.483, while
the combined objective achieves 0.509, providing no additional gain over
\(L_{\mathrm{corr}}\) alone (0.511; \hyperref[table-2]{Table 2).}

{\setlength{\LTcapwidth}{\linewidth}\captionsetup{font=normalsize}
\begin{longtable}[]{@{}lll@{}}
\caption*{\phantomsection\label{table-2}\textbf{\hyperref[table-2]{Table 2.} Interaction between
weighting and correlation training.} The \protect\texttt{tiny/light}
configuration on Cords, with validation-selected \(\gamma=2.4\) when
weighting is enabled. Abundance test \(R^2\) (mean ± s.d., five
folds).}\tabularnewline
\toprule\noalign{}
Configuration & \(\alpha=0\) & \(\alpha=1.33\) \\
\midrule\noalign{}
\endfirsthead
\toprule\noalign{}
Configuration & \(\alpha=0\) & \(\alpha=1.33\) \\
\midrule\noalign{}
\endhead
\bottomrule\noalign{}
\endlastfoot
Weighting off & \(0.462\pm0.042\) & \(0.511\pm0.042\) \\
Weighting on (\(\gamma=2.4\)) & \(0.483\pm0.045\) & \(0.509\pm0.045\) \\
\end{longtable}
}

\subsection{Robustness across cell-type annotation
granularities}\label{robustness-across-cell-type-annotation-granularities}

Cords provides three levels of cell-type annotation granularity (6, 22
and 30 classes), allowing us to assess whether the benefit of
correlation supervision persists across label resolutions.
\(L_{\mathrm{corr}}\)-MAE achieves higher mean abundance \(R^2\) than
vanilla MAE at all three levels, while channel correlations also
outperform vanilla MAE at every level \hyperref[table-s9]{(Table S9).}
However, these aggregate scores mask substantial variation across cell
types in Cords, with prediction performance broadly tracking cell-type
abundance \hyperref[table-s10]{(Table S10).}

\section{Discussion and Conclusion}\label{discussion-and-conclusion}

Our findings support cross-marker supervision as a way to improve
representations of multiplexed tissue images without increasing encoder
size. Building on masked reconstruction (\citeproc{ref-he2022mae}{He et
al. 2022}) and microscopy-specific objective adaptations
(\citeproc{ref-kraus2024}{{Kraus et al.} 2024}), we introduce an
auxiliary loss for predicting whole-tile cross-marker relationships to
encourage learning biologically relevant patterns of marker
co-variation. Our results indicate that adapting the training objective
to the statistical structure of multiplexed images can improve the
transfer of methods from natural images to the biomedical domain.

As the development and adoption of foundation models expand in
biomedicine, rigorous comparisons under common downstream protocols,
including statistical and untrained baselines, are essential to
establish the benefits of current model architectures and the
contributions of pretraining and model scaling. The strong but
cohort-dependent performance of channel correlations, together with the
untrained-encoder results, illustrates why model scale and pretraining
alone are insufficient evidence of improved representation quality.

The results reveal a distinction between tile-level cell-composition
prediction and patient-level clinical classification. Cell-composition
targets describe the cells present within the evaluated tile, providing
a direct correspondence between the image and its prediction target.
Both capacity scaling and correlation supervision improve performance on
these tasks. For patient-level classification, results are more variable
and scaling provides inconsistent gains. Although \(L_{\mathrm{corr}}\)
produces more consistent improvements, it remains unclear how reliably
patient-level clinical endpoints can be inferred from the small tissue
regions sampled by IMC. Interpreting patient-level performance therefore
requires considering both the biological information captured by the
sampled tissue regions and the model's ability to extract it.

\section*{Code and data availability}\label{code-and-data-availability}
\addcontentsline{toc}{section}{Code and data availability}

We used the data and associated resources provided with the original
publications (\citeproc{ref-cords2024}{{Cords et al.} 2024};
\citeproc{ref-danenberg2022}{{Danenberg et al.} 2022}).

Code will be released at
\href{https://github.com/adrianomartinelli/neurips-ml4spatial-public}{github.com/adrianomartinelli/neurips-ml4spatial-public}.

\section*{Funding}\label{funding}
\addcontentsline{toc}{section}{Funding}

This project has been made possible in part by grant number 2024-345909
from the Chan-Zuckerberg Initiative DAF, an advised fund of Silicon
Valley Community Foundation, and by the Swiss National Science
Foundation (SNSF) grant \#202297 to M.K.d.J. and M.R.

\section*{Competing interests}\label{competing-interests}
\addcontentsline{toc}{section}{Competing interests}

The authors declare no competing interests.

\section*{Author contributions}\label{author-contributions}
\addcontentsline{toc}{section}{Author contributions}

A.M. conceived the project, developed the methodology and software,
performed all experiments and analyses, and wrote the manuscript. M.R.
secured funding. M.K.d.J. provided data for preliminary experiments.
M.R. and M.K.d.J. contributed to scientific discussions. All authors
reviewed and approved the manuscript.

\appendix

\section{Training and evaluation protocol}\label{appendix-a.-training-and-evaluation-protocol}

\subsection{Architecture
configurations}\label{architecture-configurations}

All configurations use \(16\,\mathrm{px}\) patches and cohort-specific
input channels. Encoder and decoder capacities vary independently; the
heavy decoder follows the original MAE configuration
(\citeproc{ref-he2022mae}{He et al. 2022}).

{\setlength{\LTcapwidth}{\linewidth}\captionsetup{font=normalsize}
\begin{longtable}[]{@{}
  >{\raggedright\arraybackslash}p{(\linewidth - 8\tabcolsep) * \real{0.2000}}
  >{\raggedright\arraybackslash}p{(\linewidth - 8\tabcolsep) * \real{0.2000}}
  >{\raggedright\arraybackslash}p{(\linewidth - 8\tabcolsep) * \real{0.2000}}
  >{\raggedright\arraybackslash}p{(\linewidth - 8\tabcolsep) * \real{0.2000}}
  >{\raggedright\arraybackslash}p{(\linewidth - 8\tabcolsep) * \real{0.2000}}@{}}
\caption*{\phantomsection\label{table-s1}\textbf{\hyperref[table-s1]{Table S1.} Encoder--decoder
configurations.} Decoder width, depth and attention heads for the four
evaluated configurations.}\tabularnewline
\toprule\noalign{}
\begin{minipage}[b]{\linewidth}\raggedright
Configuration
\end{minipage} & \begin{minipage}[b]{\linewidth}\raggedright
Encoder
\end{minipage} & \begin{minipage}[b]{\linewidth}\raggedright
Decoder width
\end{minipage} & \begin{minipage}[b]{\linewidth}\raggedright
Decoder blocks
\end{minipage} & \begin{minipage}[b]{\linewidth}\raggedright
Decoder heads
\end{minipage} \\
\midrule\noalign{}
\endfirsthead
\toprule\noalign{}
\begin{minipage}[b]{\linewidth}\raggedright
Configuration
\end{minipage} & \begin{minipage}[b]{\linewidth}\raggedright
Encoder
\end{minipage} & \begin{minipage}[b]{\linewidth}\raggedright
Decoder width
\end{minipage} & \begin{minipage}[b]{\linewidth}\raggedright
Decoder blocks
\end{minipage} & \begin{minipage}[b]{\linewidth}\raggedright
Decoder heads
\end{minipage} \\
\midrule\noalign{}
\endhead
\bottomrule\noalign{}
\endlastfoot
\texttt{tiny/light} & ViT-Tiny & 128 & 1 & 4 \\
\texttt{tiny/heavy} & ViT-Tiny & 512 & 8 & 16 \\
\texttt{small/light} & ViT-S & 128 & 1 & 4 \\
\texttt{small/heavy} & ViT-S & 512 & 8 & 16 \\
\end{longtable}
}

{\setlength{\LTcapwidth}{\linewidth}\captionsetup{font=normalsize}
\begin{longtable}[]{@{}
  >{\raggedright\arraybackslash}p{(\linewidth - 10\tabcolsep) * \real{0.1364}}
  >{\raggedright\arraybackslash}p{(\linewidth - 10\tabcolsep) * \real{0.1364}}
  >{\raggedleft\arraybackslash}p{(\linewidth - 10\tabcolsep) * \real{0.1818}}
  >{\raggedleft\arraybackslash}p{(\linewidth - 10\tabcolsep) * \real{0.1818}}
  >{\raggedleft\arraybackslash}p{(\linewidth - 10\tabcolsep) * \real{0.1818}}
  >{\raggedleft\arraybackslash}p{(\linewidth - 10\tabcolsep) * \real{0.1818}}@{}}
\caption*{\phantomsection\label{table-s2}\textbf{\hyperref[table-s2]{Table S2.} Trainable parameters
(millions).} Counts per component for each cohort and
configuration.}\tabularnewline
\toprule\noalign{}
\begin{minipage}[b]{\linewidth}\raggedright
Cohort
\end{minipage} & \begin{minipage}[b]{\linewidth}\raggedright
Configuration
\end{minipage} & \begin{minipage}[b]{\linewidth}\raggedleft
Encoder
\end{minipage} & \begin{minipage}[b]{\linewidth}\raggedleft
Decoder
\end{minipage} & \begin{minipage}[b]{\linewidth}\raggedleft
Correlation head
\end{minipage} & \begin{minipage}[b]{\linewidth}\raggedleft
Total with \(L_{\mathrm{corr}}\)
\end{minipage} \\
\midrule\noalign{}
\endfirsthead
\toprule\noalign{}
\begin{minipage}[b]{\linewidth}\raggedright
Cohort
\end{minipage} & \begin{minipage}[b]{\linewidth}\raggedright
Configuration
\end{minipage} & \begin{minipage}[b]{\linewidth}\raggedleft
Encoder
\end{minipage} & \begin{minipage}[b]{\linewidth}\raggedleft
Decoder
\end{minipage} & \begin{minipage}[b]{\linewidth}\raggedleft
Correlation head
\end{minipage} & \begin{minipage}[b]{\linewidth}\raggedleft
Total with \(L_{\mathrm{corr}}\)
\end{minipage} \\
\midrule\noalign{}
\endhead
\bottomrule\noalign{}
\endlastfoot
Cords & \texttt{tiny/light} & 7.305 & 1.544 & 0.094 & 8.944 \\
Cords & \texttt{tiny/heavy} & 7.305 & 30.573 & 0.094 & 37.972 \\
Cords & \texttt{small/light} & 25.227 & 1.569 & 0.224 & 27.021 \\
Cords & \texttt{small/heavy} & 25.227 & 30.671 & 0.224 & 56.123 \\
Danenberg & \texttt{tiny/light} & 7.207 & 1.478 & 0.087 & 8.772 \\
Danenberg & \texttt{tiny/heavy} & 7.207 & 30.310 & 0.087 & 37.604 \\
Danenberg & \texttt{small/light} & 25.031 & 1.503 & 0.210 & 26.743 \\
Danenberg & \texttt{small/heavy} & 25.031 & 30.408 & 0.210 & 55.648 \\
\end{longtable}
}

Counts include trainable parameters used by each component and exclude
fixed positional embeddings and the unused encoder mask token retained
by the backbone library. Vanilla MAE omits the correlation head. The
decoder and correlation head are discarded after pretraining, leaving
the encoder for downstream feature extraction. Counts differ between
cohorts because the input and reconstruction projections depend on the
channel count.

\subsection{Cross-marker correlation
loss}\label{cross-marker-correlation-loss}

Let \(c_{bij}\) and \(\hat{c}_{bij}\) denote the target and predicted
correlations for markers \(i\) and \(j\) in tile \(b\). We compute a
channel-activity score \(a_{bc}\) from each marker's within-tile
standard deviation \(\sigma_{bc}\):

\[a_{bc}=\frac{\sigma_{bc}}{\max(\max_k\sigma_{bk},\epsilon)}.\]

The product \(a_{bi}a_{bj}\) weights each marker pair. Nearly constant
markers contribute little, and zero-variance markers have zero weight.
The batch loss is

\[L_{\mathrm{corr}}=
\frac{\sum_b\sum_{i<j}a_{bi}a_{bj}(\hat{c}_{bij}-c_{bij})^2}
{\max\!\left(\sum_b\sum_{i<j}a_{bi}a_{bj},\epsilon\right)}.\]

We set \(\epsilon=10^{-6}\).

\subsection{Reconstruction weighting}\label{reconstruction-weighting}

Let \(v\) be the mean preprocessed intensity of marker \(c\) in a patch,
and \(q_{0.99,c}\) the 99th percentile of these patch means across
training tiles, including zero-valued patches. We compute an
unnormalised weight \(u_c(v)\), normalize it by its marker-specific
mean, and cap it:

\[u_c(v)=w_{\min}+\left(v/q_{0.99,c}\right)^\gamma,
\qquad
 t_c(v)=\min\!\left(\frac{u_c(v)}{\mu_{u,c}},w_{\max}\right).\]

The final weight restores unit mean after capping:

\[w_c(v)=\frac{t_c(v)}{\mu_{t,c}}.\]

Here \(\mu_{u,c}\) is the mean weight for marker \(c\) before capping,
and \(\mu_{t,c}\) is its mean after capping. We estimate both means from
training-set patch intensities using 101 quantiles at equally spaced
probability levels. Numerical floors of \(10^{-8}\) prevent division by
zero.

We use \(w_{\min}=0.02\) to retain supervision on zero-intensity patches
and \(w_{\max}=10\) to limit extreme normalized weights. Because the
final renormalization follows capping, the final maximum can exceed
\(w_{\max}\). The interaction experiment uses validation-selected
\(\gamma=2.4\); \hyperref[table-s8]{Table S8} reports the exponent
sweep.

\subsection{Pretraining and
augmentation}\label{pretraining-and-augmentation}

All Cords and Danenberg MAEs use the same training protocol: 10,000
optimiser steps with batch size 128 using AdamW (peak learning rate
\(6\times10^{-4}\), weight decay 0.05). The learning rate warms linearly
for 1,000 steps from \(10^{-3}\) of its peak, then follows cosine
annealing to zero. Training augmentations comprise independent
horizontal and vertical flips, rotations by multiples of \(90^\circ\),
and per-channel multiplicative intensity jitter sampled from
\(\mathcal U(0.8,1.2)\). Checkpoints are written every 10 minutes and
selected using validation cell type abundance \(R^2\) as described in
the main text.

\subsection{Clinical labels and MIL
readout}\label{clinical-labels-and-mil-readout}

The MIL readout projects each embedding to 128 hidden units and uses
dropout 0.25. It is trained for 30 epochs with cross-entropy and AdamW
(learning rate \(2\times10^{-4}\), weight decay \(10^{-4}\)), using one
variable-length patient bag per optimisation step. Instance features are
standardised using training-split statistics. Classification performance
is reported as macro-F1.

Following VirTues (\citeproc{ref-virtues}{{Wenckstern et al.} 2026}),
Cords histological subtype classification is restricted to
adenocarcinoma (1,079 annotated cores) and squamous cell carcinoma
(687). We exclude 72 cores from four rarer histologies and cores without
subtype annotations. Danenberg tasks use METABRIC annotations, with
patient bags grouped by METABRIC patient identifier; patients missing a
task's label are excluded from that task.

{\setlength{\LTcapwidth}{\linewidth}\captionsetup{font=normalsize}
\begin{longtable}[]{@{}llrr@{}}
\caption*{\phantomsection\label{table-s3}\textbf{\hyperref[table-s3]{Table S3.} Danenberg clinical
labels.} Counts refer to the 718 patients before task-specific
exclusion.}\tabularnewline
\toprule\noalign{}
Task & Class & Patients & Missing labels \\
\midrule\noalign{}
\endfirsthead
\toprule\noalign{}
Task & Class & Patients & Missing labels \\
\midrule\noalign{}
\endhead
\bottomrule\noalign{}
\endlastfoot
Histological grade & Grade 1 & 67 & 24 \\
& Grade 2 & 250 & \\
& Grade 3 & 377 & \\
PAM50 molecular subtype & Luminal A & 228 & 108 \\
& Luminal B & 161 & \\
& Basal & 87 & \\
& Normal-like & 73 & \\
& HER2 & 61 & \\
ER status & Positive & 541 & 27 \\
& Negative & 150 & \\
\end{longtable}
}

\subsection{VirTues comparison
protocol}\label{virtues-comparison-protocol}

For Cords, our channel mapping excludes the merged DNA intercalator
channel and PNAd, which lacks a UniProt identifier. Both encoders
therefore use the same 40 protein-marker channels. VirTues inputs
undergo per-image, per-channel 99th-percentile clipping, \(\log(1+x)\)
transformation, cohort-level channel standardisation, and a \(3\times3\)
Gaussian blur with \(\sigma=1\).

VirTues' published Cords subtype macro-F1 is 0.856, compared with 0.829
under our common readout. Mean-pooling its patch-summary tokens, rather
than supplying all tokens directly to attention-based MIL, may
contribute to this difference.

\subsection{Selected correlation-loss
weights}\label{selected-correlation-loss-weights}

Cords uses \(\alpha=1.33\) for all capacities. Danenberg uses
\(\alpha=4.4\) for \texttt{tiny/light} and \(\alpha=1.33\) otherwise.
These values are selected from mean validation abundance \(R^2\) across
folds and reused across clinical tasks. The candidate non-zero values
span approximately two orders of magnitude \hyperref[table-s5]{(Table
S5).}

\section{Complete results, correlation-loss sensitivity and capacity ablations}\label{appendix-b.-complete-results-correlation-loss-sensitivity-and-capacity-ablations}

\hyperref[table-s4]{Table S4} reports all evaluated representations and
four MAE capacities across the six primary endpoints.

{\setlength{\LTcapwidth}{\linewidth}\captionsetup{font=normalsize}\AtBeginEnvironment{longtable}{\fontsize{8}{10}\selectfont}\setlength{\tabcolsep}{3pt}\medmuskip=1mu\thickmuskip=1mu
\begin{longtable}[]{@{}
  >{\raggedright\arraybackslash}p{(\linewidth - 12\tabcolsep) * \real{0.2300}}
  >{\centering\arraybackslash}p{(\linewidth - 12\tabcolsep) * \real{0.1283}}
  >{\centering\arraybackslash}p{(\linewidth - 12\tabcolsep) * \real{0.1283}}
  >{\centering\arraybackslash}p{(\linewidth - 12\tabcolsep) * \real{0.1283}}
  >{\centering\arraybackslash}p{(\linewidth - 12\tabcolsep) * \real{0.1283}}
  >{\centering\arraybackslash}p{(\linewidth - 12\tabcolsep) * \real{0.1283}}
  >{\centering\arraybackslash}p{(\linewidth - 12\tabcolsep) * \real{0.1283}}@{}}
\caption*{\phantomsection\label{table-s4}\textbf{\hyperref[table-s4]{Table S4.} Primary downstream
results.} Test \(R^2\) and macro-F1 (mean ± s.d., five patient-grouped
folds). Higher is better (\(\uparrow\)); bold entries indicate the
highest mean score for each endpoint. For \(L_{\mathrm{corr}}\)-MAE,
\(\alpha\) is selected using validation abundance \(R^2\) and fixed
across clinical tasks. Configuration names give the encoder/decoder
pair: tiny and small denote ViT-Tiny and ViT-S encoders, while light and
heavy denote the decoder configurations specified in Appendix
\hyperref[architecture-configurations]{A.1}.}\tabularnewline
\toprule\noalign{}
\begin{minipage}[b]{\linewidth}\centering
\end{minipage} &
\multicolumn{2}{>{\centering\arraybackslash}p{(\linewidth - 12\tabcolsep) * \real{0.2567} + 2\tabcolsep}}{%
\begin{minipage}[b]{\linewidth}\centering
Cords
\end{minipage}} &
\multicolumn{4}{>{\centering\arraybackslash}p{(\linewidth - 12\tabcolsep) * \real{0.5133} + 6\tabcolsep}@{}}{%
\begin{minipage}[b]{\linewidth}\centering
Danenberg
\end{minipage}} \\
\begin{minipage}[b]{\linewidth}\centering
Representation
\end{minipage} & \begin{minipage}[b]{\linewidth}\centering
Abundance \mbox{\(R^2\uparrow\)}
\end{minipage} & \begin{minipage}[b]{\linewidth}\centering
Subtype F1 \mbox{\(\uparrow\)}
\end{minipage} & \begin{minipage}[b]{\linewidth}\centering
Abundance \mbox{\(R^2\uparrow\)}
\end{minipage} & \begin{minipage}[b]{\linewidth}\centering
Grade F1 \mbox{\(\uparrow\)}
\end{minipage} & \begin{minipage}[b]{\linewidth}\centering
PAM50 F1 \mbox{\(\uparrow\)}
\end{minipage} & \begin{minipage}[b]{\linewidth}\centering
ER F1 \mbox{\(\uparrow\)}
\end{minipage} \\
\midrule\noalign{}
\endfirsthead
\toprule\noalign{}
\begin{minipage}[b]{\linewidth}\centering
\end{minipage} &
\multicolumn{2}{>{\centering\arraybackslash}p{(\linewidth - 12\tabcolsep) * \real{0.2567} + 2\tabcolsep}}{%
\begin{minipage}[b]{\linewidth}\centering
Cords
\end{minipage}} &
\multicolumn{4}{>{\centering\arraybackslash}p{(\linewidth - 12\tabcolsep) * \real{0.5133} + 6\tabcolsep}@{}}{%
\begin{minipage}[b]{\linewidth}\centering
Danenberg
\end{minipage}} \\
\begin{minipage}[b]{\linewidth}\centering
Representation
\end{minipage} & \begin{minipage}[b]{\linewidth}\centering
Abundance \mbox{\(R^2\uparrow\)}
\end{minipage} & \begin{minipage}[b]{\linewidth}\centering
Subtype F1 \mbox{\(\uparrow\)}
\end{minipage} & \begin{minipage}[b]{\linewidth}\centering
Abundance \mbox{\(R^2\uparrow\)}
\end{minipage} & \begin{minipage}[b]{\linewidth}\centering
Grade F1 \mbox{\(\uparrow\)}
\end{minipage} & \begin{minipage}[b]{\linewidth}\centering
PAM50 F1 \mbox{\(\uparrow\)}
\end{minipage} & \begin{minipage}[b]{\linewidth}\centering
ER F1 \mbox{\(\uparrow\)}
\end{minipage} \\
\midrule\noalign{}
\endhead
\bottomrule\noalign{}
\endlastfoot
Channel means & \mbox{\(0.411\pm0.036\)} & \mbox{\(0.807\pm0.016\)} &
\mbox{\(0.287\pm0.094\)} & \mbox{\(0.448\pm0.034\)} &
\mbox{\(0.383\pm0.058\)} & \mbox{\(0.800\pm0.034\)} \\
Channel correlations & \mbox{\(0.496\pm0.052\)} &
\mbox{\(0.791\pm0.022\)} & \mbox{\(0.334\pm0.040\)} &
\mbox{\(0.497\pm0.041\)} & \mbox{\(0.449\pm0.080\)} &
\mbox{\(0.814\pm0.076\)} \\
\midrule
Untrained ViT-Tiny & \mbox{\(0.424\pm0.042\)} & \mbox{\(0.791\pm0.029\)}
& \mbox{\(0.396\pm0.037\)} & \mbox{\(0.435\pm0.035\)} &
\mbox{\(0.374\pm0.060\)} & \mbox{\(0.759\pm0.051\)} \\
Untrained ViT-S & \mbox{\(0.461\pm0.036\)} & \mbox{\(0.791\pm0.019\)} &
\mbox{\(0.421\pm0.042\)} & \mbox{\(0.509\pm0.040\)} &
\mbox{\(0.349\pm0.057\)} & \mbox{\(0.760\pm0.048\)} \\
\midrule
VirTues, untrained (34.0M) & \mbox{\(0.448\pm0.056\)} &
\mbox{\(0.740\pm0.028\)} & \mbox{\(0.395\pm0.043\)} &
\mbox{\(0.448\pm0.066\)} & \mbox{\(0.344\pm0.041\)} &
\mbox{\(0.706\pm0.062\)} \\
VirTues, pretrained (34.0M) & \mbox{\(0.480\pm0.048\)} &
\mbox{\(0.829\pm0.022\)} & \mbox{\(0.413\pm0.034\)} &
\mbox{\(0.544\pm0.047\)} & \mbox{\(0.420\pm0.046\)} &
\mbox{\(0.819\pm0.050\)} \\
\midrule
Vanilla MAE (tiny/light) & \mbox{\(0.462\pm0.042\)} &
\mbox{\(0.811\pm0.017\)} & \mbox{\(0.442\pm0.044\)} &
\mbox{\(0.457\pm0.040\)} & \mbox{\(0.391\pm0.056\)} &
\mbox{\(0.787\pm0.049\)} \\
\mbox{\(L_{\mathrm{corr}}\)}-MAE (tiny/light) & \mbox{\(0.511\pm0.042\)}
& \mbox{\(0.835\pm0.020\)} & \mbox{\(0.480\pm0.040\)} &
\mbox{\(0.529\pm0.046\)} & \mbox{\(\symbf{0.467\pm0.075}\)} &
\mbox{\(\symbf{0.839\pm0.060}\)} \\
Vanilla MAE (tiny/heavy) & \mbox{\(0.474\pm0.042\)} &
\mbox{\(0.817\pm0.014\)} & \mbox{\(0.447\pm0.046\)} &
\mbox{\(0.516\pm0.052\)} & \mbox{\(0.373\pm0.077\)} &
\mbox{\(0.770\pm0.029\)} \\
\mbox{\(L_{\mathrm{corr}}\)}-MAE (tiny/heavy) & \mbox{\(0.509\pm0.047\)}
& \mbox{\(0.828\pm0.008\)} & \mbox{\(0.490\pm0.040\)} &
\mbox{\(0.517\pm0.032\)} & \mbox{\(0.430\pm0.048\)} &
\mbox{\(0.826\pm0.070\)} \\
Vanilla MAE (small/light) & \mbox{\(0.485\pm0.046\)} &
\mbox{\(0.817\pm0.025\)} & \mbox{\(0.449\pm0.047\)} &
\mbox{\(0.465\pm0.068\)} & \mbox{\(0.394\pm0.078\)} &
\mbox{\(0.746\pm0.036\)} \\
\mbox{\(L_{\mathrm{corr}}\)}-MAE (small/light) &
\mbox{\(0.543\pm0.041\)} & \mbox{\(0.832\pm0.026\)} &
\mbox{\(0.503\pm0.042\)} & \mbox{\(0.523\pm0.035\)} &
\mbox{\(0.452\pm0.058\)} & \mbox{\(0.812\pm0.056\)} \\
Vanilla MAE (small/heavy) & \mbox{\(0.496\pm0.047\)} &
\mbox{\(0.812\pm0.017\)} & \mbox{\(0.469\pm0.036\)} &
\mbox{\(0.522\pm0.049\)} & \mbox{\(0.385\pm0.052\)} &
\mbox{\(0.778\pm0.040\)} \\
\mbox{\(L_{\mathrm{corr}}\)}-MAE (small/heavy) &
\mbox{\(\symbf{0.546\pm0.042}\)} & \mbox{\(\symbf{0.838\pm0.035}\)} &
\mbox{\(\symbf{0.510\pm0.045}\)} & \mbox{\(\symbf{0.556\pm0.032}\)} &
\mbox{\(0.428\pm0.063\)} & \mbox{\(0.816\pm0.047\)} \\
\end{longtable}
}

\subsection{Correlation-loss weight}\label{correlation-loss-weight}

{\setlength{\LTcapwidth}{\linewidth}\captionsetup{font=normalsize}
\begin{longtable}[]{@{}lll@{}}
\caption*{\phantomsection\label{table-s5}\textbf{\hyperref[table-s5]{Table S5.} Correlation-loss sweep
and controls.} Test abundance \(R^2\) (mean ± s.d., five folds). The
sweep uses the \protect\texttt{tiny/light} configuration in both
cohorts. Bold entries show the test score at the \(\alpha\) selected
using mean validation abundance \(R^2\) across folds for each
cohort.}\tabularnewline
\toprule\noalign{}
Representation & Cords & Danenberg \\
\midrule\noalign{}
\endfirsthead
\toprule\noalign{}
Representation & Cords & Danenberg \\
\midrule\noalign{}
\endhead
\bottomrule\noalign{}
\endlastfoot
Channel means & 0.411 ± 0.036 & 0.287 ± 0.094 \\
Channel correlations & 0.496 ± 0.052 & 0.334 ± 0.040 \\
Untrained encoder & 0.424 ± 0.042 & 0.396 ± 0.037 \\
MAE, \(\alpha=0\) & 0.462 ± 0.042 & 0.442 ± 0.044 \\
MAE, \(\alpha=1.33\) & \textbf{0.511 ± 0.042} & 0.482 ± 0.040 \\
MAE, \(\alpha=4.40\) & 0.510 ± 0.045 & \textbf{0.480 ± 0.040} \\
MAE, \(\alpha=14.59\) & 0.508 ± 0.041 & 0.477 ± 0.040 \\
MAE, \(\alpha=43.80\) & 0.500 ± 0.049 & 0.466 ± 0.039 \\
MAE, \(\alpha=131.31\) & 0.501 ± 0.042 & 0.466 ± 0.040 \\
\end{longtable}
}

\subsection{Fold-matched objective and capacity
comparisons}\label{fold-matched-objective-and-capacity-comparisons}

\hyperref[table-s6]{Table S6} reports fold-matched scaling comparisons
within vanilla and \(L_{\mathrm{corr}}\)-MAE; \hyperref[table-s7]{Table
S7} compares objective gains with simultaneous encoder and decoder
scaling.

{\setlength{\LTcapwidth}{\linewidth}\captionsetup{font=normalsize}
\begin{longtable}[]{@{}
  >{\raggedright\arraybackslash}p{(\linewidth - 12\tabcolsep) * \real{0.2800}}
  >{\centering\arraybackslash}p{(\linewidth - 12\tabcolsep) * \real{0.1200}}
  >{\centering\arraybackslash}p{(\linewidth - 12\tabcolsep) * \real{0.1200}}
  >{\centering\arraybackslash}p{(\linewidth - 12\tabcolsep) * \real{0.1200}}
  >{\centering\arraybackslash}p{(\linewidth - 12\tabcolsep) * \real{0.1200}}
  >{\centering\arraybackslash}p{(\linewidth - 12\tabcolsep) * \real{0.1200}}
  >{\centering\arraybackslash}p{(\linewidth - 12\tabcolsep) * \real{0.1200}}@{}}
\caption*{\phantomsection\label{table-s6}\textbf{\hyperref[table-s6]{Table S6.} Fold-matched scaling
comparisons.} Entries count the folds, out of five, in which scaling
improves the score over the \protect\texttt{tiny/light} baseline under
the same training objective. Encoder scaling uses
\protect\texttt{small/light}, decoder scaling uses
\protect\texttt{tiny/heavy}, and scaling both uses
\protect\texttt{small/heavy}. Vanilla denotes reconstruction-only MAE;
\(L_{\mathrm{corr}}\) denotes MAE trained with correlation supervision.
Totals sum across all six endpoints (30 comparisons per
column).}\tabularnewline
\toprule\noalign{}
\begin{minipage}[b]{\linewidth}\centering
\end{minipage} &
\multicolumn{2}{>{\centering\arraybackslash}p{(\linewidth - 12\tabcolsep) * \real{0.2400} + 2\tabcolsep}}{%
\begin{minipage}[b]{\linewidth}\centering
Encoder
\end{minipage}} &
\multicolumn{2}{>{\centering\arraybackslash}p{(\linewidth - 12\tabcolsep) * \real{0.2400} + 2\tabcolsep}}{%
\begin{minipage}[b]{\linewidth}\centering
Decoder
\end{minipage}} &
\multicolumn{2}{>{\centering\arraybackslash}p{(\linewidth - 12\tabcolsep) * \real{0.2400} + 2\tabcolsep}@{}}{%
\begin{minipage}[b]{\linewidth}\centering
Both
\end{minipage}} \\
\cmidrule(lr){2-3}\cmidrule(lr){4-5}\cmidrule(lr){6-7}
\begin{minipage}[b]{\linewidth}\raggedright
Endpoint
\end{minipage} & \begin{minipage}[b]{\linewidth}\centering
Vanilla
\end{minipage} & \begin{minipage}[b]{\linewidth}\centering
\(L_{\mathrm{corr}}\)
\end{minipage} & \begin{minipage}[b]{\linewidth}\centering
Vanilla
\end{minipage} & \begin{minipage}[b]{\linewidth}\centering
\(L_{\mathrm{corr}}\)
\end{minipage} & \begin{minipage}[b]{\linewidth}\centering
Vanilla
\end{minipage} & \begin{minipage}[b]{\linewidth}\centering
\(L_{\mathrm{corr}}\)
\end{minipage} \\
\midrule\noalign{}
\endfirsthead
\toprule\noalign{}
\begin{minipage}[b]{\linewidth}\centering
\end{minipage} &
\multicolumn{2}{>{\centering\arraybackslash}p{(\linewidth - 12\tabcolsep) * \real{0.2400} + 2\tabcolsep}}{%
\begin{minipage}[b]{\linewidth}\centering
Encoder
\end{minipage}} &
\multicolumn{2}{>{\centering\arraybackslash}p{(\linewidth - 12\tabcolsep) * \real{0.2400} + 2\tabcolsep}}{%
\begin{minipage}[b]{\linewidth}\centering
Decoder
\end{minipage}} &
\multicolumn{2}{>{\centering\arraybackslash}p{(\linewidth - 12\tabcolsep) * \real{0.2400} + 2\tabcolsep}@{}}{%
\begin{minipage}[b]{\linewidth}\centering
Both
\end{minipage}} \\
\cmidrule(lr){2-3}\cmidrule(lr){4-5}\cmidrule(lr){6-7}
\begin{minipage}[b]{\linewidth}\raggedright
Endpoint
\end{minipage} & \begin{minipage}[b]{\linewidth}\centering
Vanilla
\end{minipage} & \begin{minipage}[b]{\linewidth}\centering
\(L_{\mathrm{corr}}\)
\end{minipage} & \begin{minipage}[b]{\linewidth}\centering
Vanilla
\end{minipage} & \begin{minipage}[b]{\linewidth}\centering
\(L_{\mathrm{corr}}\)
\end{minipage} & \begin{minipage}[b]{\linewidth}\centering
Vanilla
\end{minipage} & \begin{minipage}[b]{\linewidth}\centering
\(L_{\mathrm{corr}}\)
\end{minipage} \\
\midrule\noalign{}
\endhead
\bottomrule\noalign{}
\endlastfoot
Cords abundance & 5 / 5 & 5 / 5 & 5 / 5 & 2 / 5 & 5 / 5 & 5 / 5 \\
Cords subtype & 3 / 5 & 2 / 5 & 4 / 5 & 2 / 5 & 3 / 5 & 3 / 5 \\
Danenberg abundance & 4 / 5 & 5 / 5 & 3 / 5 & 4 / 5 & 5 / 5 & 5 / 5 \\
Danenberg grade & 3 / 5 & 2 / 5 & 3 / 5 & 3 / 5 & 4 / 5 & 2 / 5 \\
Danenberg PAM50 & 2 / 5 & 3 / 5 & 1 / 5 & 1 / 5 & 1 / 5 & 1 / 5 \\
Danenberg ER & 0 / 5 & 0 / 5 & 1 / 5 & 2 / 5 & 2 / 5 & 1 / 5 \\
\textbf{Total} & \textbf{17 / 30} & \textbf{17 / 30} & \textbf{17 / 30}
& \textbf{14 / 30} & \textbf{20 / 30} & \textbf{17 / 30} \\
\end{longtable}
}

{\setlength{\LTcapwidth}{\linewidth}\captionsetup{font=normalsize}
\begin{longtable}[]{@{}ll@{}}
\caption*{\phantomsection\label{table-s7}\textbf{\hyperref[table-s7]{Table S7.} Objective gain versus
combined capacity gain.} Both gains are measured from vanilla
\protect\texttt{tiny/light}: adding \(L_{\mathrm{corr}}\) at fixed
capacity versus scaling to vanilla \protect\texttt{small/heavy}. Entries
count the folds, out of five, in which the objective gain is larger.
These are the positive differences plotted in \hyperref[figure-3]{Figure
3's} lower panel.}\tabularnewline
\toprule\noalign{}
Endpoint & Objective \textgreater{} capacity, wins / 5 \\
\midrule\noalign{}
\endfirsthead
\toprule\noalign{}
Endpoint & Objective \textgreater{} capacity, wins / 5 \\
\midrule\noalign{}
\endhead
\bottomrule\noalign{}
\endlastfoot
Cords abundance & 5 \\
Cords subtype & 4 \\
Danenberg abundance & 4 \\
Danenberg grade & 3 \\
Danenberg PAM50 & 5 \\
Danenberg ER & 4 \\
\textbf{Total} & \textbf{25 / 30} \\
\end{longtable}
}

\section{Sensitivity to the patch-weighting exponent}\label{appendix-c.-sensitivity-to-the-patch-weighting-exponent}

\subsection{Patch-weighting exponent}\label{patch-weighting-exponent}

\hyperref[table-s8]{Table S8} reports the exponent sweep without
correlation supervision (\(\alpha=0\)); the validation-selected
\(\gamma=2.4\) is used in the interaction experiment in
\hyperref[table-2]{Table 2.}

{\setlength{\LTcapwidth}{\linewidth}\captionsetup{font=normalsize}
\begin{longtable}[]{@{}ll@{}}
\caption*{\phantomsection\label{table-s8}\textbf{\hyperref[table-s8]{Table S8.} Patch-weighting sweep on
Cords.} Test abundance \(R^2\) (mean ± s.d., five folds),
\protect\texttt{tiny/light}, \(\alpha=0\), \(w_{\min}=0.02\). Bold marks
the validation-selected weighting configuration used in the interaction
experiment \hyperref[table-2]{(Table 2).} Weighting is defined in
Appendix \hyperref[reconstruction-weighting]{A.3}.}\tabularnewline
\toprule\noalign{}
Configuration & \(R^2\) \\
\midrule\noalign{}
\endfirsthead
\toprule\noalign{}
Configuration & \(R^2\) \\
\midrule\noalign{}
\endhead
\bottomrule\noalign{}
\endlastfoot
Weighting off (uniform) & 0.462 ± 0.042 \\
\(\gamma=0.5\) & 0.473 ± 0.048 \\
\(\gamma=1.0\) & 0.480 ± 0.045 \\
\(\gamma=1.5\) & 0.482 ± 0.054 \\
\(\gamma=2.0\) & 0.486 ± 0.045 \\
\(\gamma=2.4\) & \textbf{0.483 ± 0.045} \\
\(\gamma=3.0\) & 0.478 ± 0.048 \\
\end{longtable}
}

\section{Cell-type annotation and phenotype-level results}\label{appendix-d.-cell-type-annotation-and-phenotype-level-results}

\subsection{Cell-type annotation
granularity}\label{cell-type-annotation-granularity}

\hyperref[table-s9]{Table S9} compares three Cords annotation tiers,
with granular labels \texttt{Other} and \texttt{other} merged. The
correlation-loss weight \(\alpha\) is selected independently at each
tier using validation abundance \(R^2\).

{\setlength{\LTcapwidth}{\linewidth}\captionsetup{font=normalsize}
\begin{longtable}[]{@{}
  >{\raggedright\arraybackslash}p{(\linewidth - 6\tabcolsep) * \real{0.2500}}
  >{\raggedright\arraybackslash}p{(\linewidth - 6\tabcolsep) * \real{0.2500}}
  >{\raggedright\arraybackslash}p{(\linewidth - 6\tabcolsep) * \real{0.2500}}
  >{\raggedright\arraybackslash}p{(\linewidth - 6\tabcolsep) * \real{0.2500}}@{}}
\caption*{\phantomsection\label{table-s9}\textbf{\hyperref[table-s9]{Table S9.} Cords cell-type
granularity.} Abundance test \(R^2\) (mean ± s.d., five folds) for
\protect\texttt{tiny/light}.}\tabularnewline
\toprule\noalign{}
\begin{minipage}[b]{\linewidth}\raggedright
Representation
\end{minipage} & \begin{minipage}[b]{\linewidth}\raggedright
Coarse (6)
\end{minipage} & \begin{minipage}[b]{\linewidth}\raggedright
Default (22)
\end{minipage} & \begin{minipage}[b]{\linewidth}\raggedright
Granular (30)
\end{minipage} \\
\midrule\noalign{}
\endfirsthead
\toprule\noalign{}
\begin{minipage}[b]{\linewidth}\raggedright
Representation
\end{minipage} & \begin{minipage}[b]{\linewidth}\raggedright
Coarse (6)
\end{minipage} & \begin{minipage}[b]{\linewidth}\raggedright
Default (22)
\end{minipage} & \begin{minipage}[b]{\linewidth}\raggedright
Granular (30)
\end{minipage} \\
\midrule\noalign{}
\endhead
\bottomrule\noalign{}
\endlastfoot
Channel means & \(0.596\pm0.013\) & \(0.411\pm0.036\) &
\(0.392\pm0.027\) \\
Channel correlations & \(0.714\pm0.013\) & \(0.496\pm0.052\) &
\(0.452\pm0.037\) \\
Untrained encoder & \(0.648\pm0.014\) & \(0.424\pm0.042\) &
\(0.394\pm0.028\) \\
MAE, \(\alpha=0\) & \(0.692\pm0.019\) & \(0.462\pm0.042\) &
\(0.423\pm0.033\) \\
MAE, validation-selected \(\alpha\) & \(0.740\pm0.013\) &
\(0.511\pm0.042\) & \(0.467\pm0.032\) \\
\end{longtable}
}

\subsection{Phenotype-level abundance
prediction}\label{phenotype-level-abundance-prediction}

\hyperref[table-s10]{Table S10} reports Cords phenotype-level scores for
the validation-selected \texttt{tiny/light} model (\(\alpha=1.33\)).
Phenotype labels follow the source annotations
(\citeproc{ref-cords2024}{{Cords et al.} 2024}).

{\setlength{\LTcapwidth}{\linewidth}\captionsetup{font=normalsize}
\begin{longtable}[]{@{}lll@{}}
\caption*{\phantomsection\label{table-s10}\textbf{\hyperref[table-s10]{Table S10.} Cords test \(R^2\) by
phenotype.} Mean ± s.d. across five folds. \(n\) is the number of test
tiles containing the phenotype, summed across folds; regression is
evaluated over all test tiles, not only tiles containing that
phenotype.}\tabularnewline
\toprule\noalign{}
Cell phenotype & \(R^2\) & \(n\) \\
\midrule\noalign{}
\endfirsthead
\toprule\noalign{}
Cell phenotype & \(R^2\) & \(n\) \\
\midrule\noalign{}
\endhead
\bottomrule\noalign{}
\endlastfoot
normal & \(0.853\pm0.004\) & 40612 \\
mCAF & \(0.783\pm0.007\) & 22341 \\
SMA\_CAF & \(0.774\pm0.018\) & 32220 \\
Myeloid & \(0.759\pm0.008\) & 31455 \\
CD8 & \(0.719\pm0.012\) & 28072 \\
Bcell & \(0.717\pm0.014\) & 12516 \\
CD4 & \(0.714\pm0.012\) & 14941 \\
Neutrophil & \(0.700\pm0.032\) & 17536 \\
hypoxic & \(0.693\pm0.039\) & 24998 \\
Other & \(0.683\pm0.019\) & 40484 \\
vCAF & \(0.590\pm0.028\) & 21732 \\
iCAF & \(0.576\pm0.024\) & 12506 \\
Blood & \(0.545\pm0.018\) & 20227 \\
Collagen\_CAF & \(0.528\pm0.032\) & 9370 \\
dCAF & \(0.503\pm0.111\) & 5256 \\
hypoxic\_CAF & \(0.437\pm0.059\) & 3774 \\
Lymphatic & \(0.351\pm0.041\) & 12229 \\
tpCAF & \(0.320\pm0.091\) & 5807 \\
IDO\_CAF & \(0.236\pm0.048\) & 2649 \\
HEV & \(0.006\pm0.024\) & 5296 \\
hypoxic\_tpCAF & \(-0.045\pm0.807\) & 1310 \\
PDPN\_CAF & \(-0.206\pm0.330\) & 799 \\
\end{longtable}
}

\clearpage

\section*{References}\label{references}
\addcontentsline{toc}{section}{References}

\protect\phantomsection\label{refs}

\end{document}